\documentclass[letterpaper,10pt,conference]{ieeeconf}
\usepackage{newtxtext}
\IEEEoverridecommandlockouts
\usepackage{float}
\usepackage{xcolor}
\definecolor{belowreftext}{HTML}{A84444}
\usepackage[T1]{fontenc}
\usepackage[utf8]{inputenc}
\usepackage{amsmath,amssymb,bm}
\usepackage{graphicx}
\usepackage{booktabs}
\usepackage{cite}
\usepackage{microtype}
\microtypesetup{protrusion=false}
\usepackage{url}
\usepackage{dblfloatfix}
\usepackage{cuted} 
\usepackage{placeins}

\newcommand{\method}{\textsc{MARLIN-VLA}}
\newcommand{\semm}{\textsc{SEMM}}
\newcommand{\seal}{\textsc{SEAL}}

\author{\begin{tabular}{c}
Qiulin Ding, Yue Jin, Aoming Liang, Wenkang Ji, Dashuai Chen, Qi Liu\\
Wentao Song, Cuibo Yang, Zhaoye Chen, Hao Chen, Weicheng Cui
\end{tabular}}

\title{MARLIN-VLA: Motion-Aware Representation Learning with\\
Intermediate-Layer Networks for Disturbed Docking}

\begin{document}
\flushbottom

\maketitle
\thispagestyle{empty}
\pagestyle{empty}

\vspace{-20pt}
\begin{strip}
\centering
\refstepcounter{figure}\label{fig:overview}
  \includegraphics[width=0.90\textwidth]{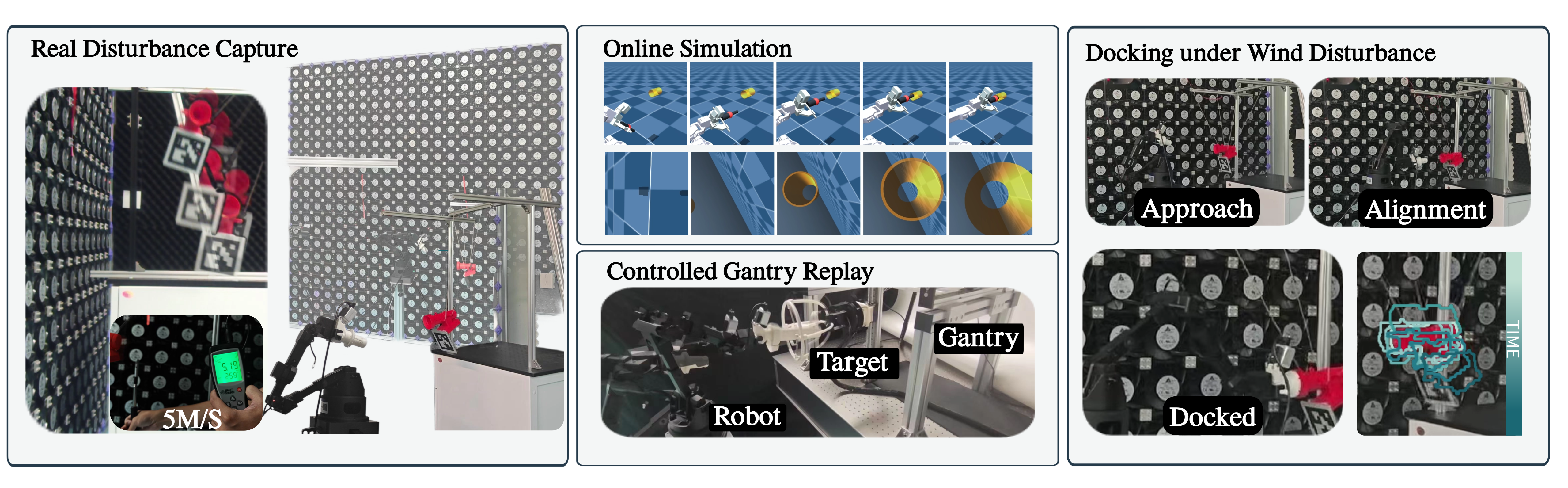}\\[0.3ex]
{\footnotesize \textbf{Fig.~\thefigure.} Overview of MARLIN-VLA and the real-to-sim-to-real pipeline for docking under wind disturbances.}
\end{strip}

\begin{abstract}

Vision-language-action (VLA) models show strong capabilities in manipulation tasks, but they struggle with fine manipulation when targets undergo wind disturbances. Docking manipulation is a representative and challenging task. This paper introduces \method{} to address this challenge through two complementary mechanisms. A simulated event-like motion map (\semm{}) injects temporal motion cues from causal RGB inputs. Intermediate hidden-layer auxiliary supervision (\seal{}) anchors physical docking geometry. In simulation, \method{} improves strict docking success from 23.1\% to 46.9\% on OpenVLA-OFT, from 11.1\% to 27.3\% on SmolVLA, and from 34.9\% to 44.7\% on $\pi_{0.5}$. On physical robot hardware, \method{} raises the replay success rate from 11.7\% to 32.2\% and successfully executes closed-loop docking under real wind loads. Ablation experiments also confirm the complementary benefits of \semm{} and \seal{}. To examine the effect of supervision depth, we train 19 models with different layer configurations. We evaluate them over 8,550 closed-loop simulation episodes to map supervision depth to docking performance. The best-performing configuration among those evaluated achieves a 57.5\% relative improvement in docking success over conventional final-layer supervision. This work provides valuable insight into auxiliary task design and hidden-space representation learning in VLAs.

\end{abstract}

\section{Introduction}

\label{sec:introduction}

\looseness=-2

Plug-in docking is a critical capability for autonomous
robots in applications such as aerial arrest and recharging under strong turbulence~\cite{jain2020flying,saviolo2023autocharge}. In these scenarios, relative motion between the robot and the docking interface can induce
large pose deviations, making reliable and fast insertion
particularly challenging~\cite{paravisi2019unmanned}. Conventional adaptive control relies on explicit mathematical models and dedicated estimators~\cite{paris2020dynamic,jayarathne2025autonomous}, often degrading under complex conditions. Although reinforcement learning can learn control policies~\cite{inoue2017deep}, it requires an environment for extensive trial and error. In addition, these policies cannot process natural language instructions for flexible task execution.

Recently, VLAs have emerged as a promising learning-based paradigm, demonstrating
generalization across a wide range of robotic manipulation tasks~\cite{brohan2023rt,kim2024openvla,kim2025fine}. 
Although recent efforts increasingly target dynamic environments, little research examines how VLAs respond to nonstationary quasi-periodic motion under unsteady wind and waves. However, such motion is common in fluid environments, as exemplified by vortex-induced vibrations. Under disturbances, trajectories exhibit recurring nonlinear patterns involving coupled motion across multiple axes. Docking manipulation serves as a representative task for evaluating how VLAs interact with moving targets.

As shown in Fig.~\ref{fig:overview}, this paper proposes \method{}, Motion-Aware Representation Learning with Intermediate-Layer Networks. \semm{} provides spatially aligned motion cues from a short causal RGB history without requiring an event camera. \seal{} introduces auxiliary heads at intermediate layers to supervise target, end-effector, and relative docking states. To the best of our knowledge, this work is the first to investigate VLA-based docking under external disturbances.

Our main contributions are as follows:

\begin{enumerate}

\item This paper formulates docking tasks under complex
quasi-periodic target motion and benchmarks docking performance in representative environments.

\item This study proposes \method{}, which combines event-inspired motion cues
from \semm{} with intermediate-layer auxiliary supervision from \seal{}.

\item We analyze supervision depth and demonstrate
the benefits of intermediate-layer supervision for VLAs.

\end{enumerate}

\begin{figure*}[!t]
    \centering
    \includegraphics[width=0.97\textwidth]{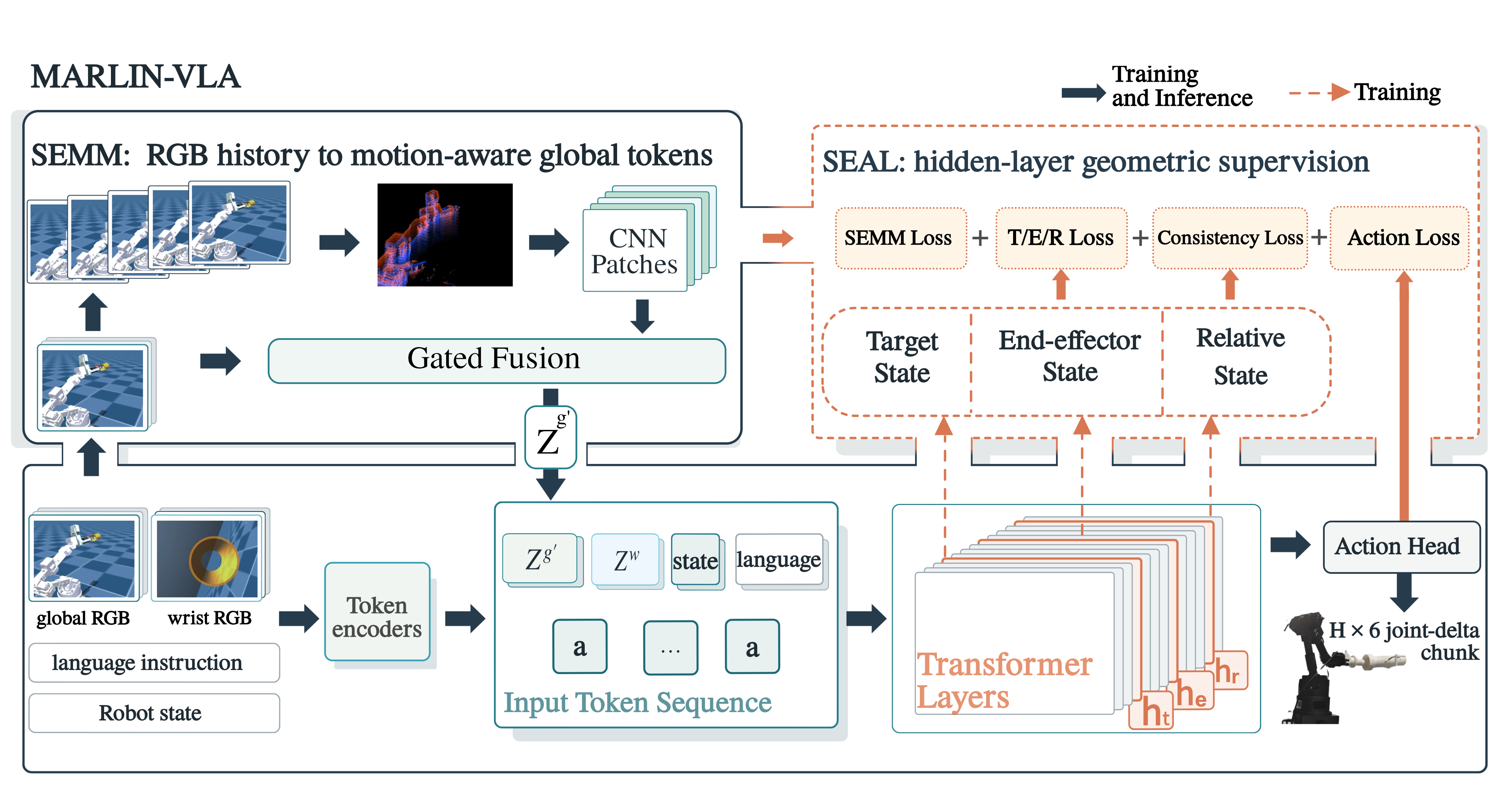}
    \caption{The architecture of \method{}, which
    includes the \semm{} and \seal{} modules.}
    \label{fig:architecture}
\end{figure*}

\section{Related Work}

\label{sec:related_work}

\looseness=-2

\subsection{Conventional Docking Methods}

Dynamic docking requires both long-range trajectory tracking and fine coaxial alignment. Traditional systems rely primarily on visual tracking and model-based disturbance compensation. For aerial docking, the method in~\cite{martinez2013vision} estimates drogue positions using calibrated markers and known geometry, focusing strictly on perception. Extending to active control, the controller in~\cite{liu2019novel} combines feedforward estimation with learned preview timing to reduce tracking lag. Beyond classical control, deep reinforcement learning addresses fluid disturbances through model-free trial and error. For underwater docking, the study in~\cite{zhang2023auv} trains policy optimization controllers to overcome wave disturbances and uncertainties.

Classical docking controllers rely on explicit target geometry, dynamic models, and visual tracking. Reinforcement learning reduces modeling requirements, but it demands costly trial-and-error training and dense reward tuning. For VLAs to support real-world deployment, they must handle tasks such as docking, where target motion demands continuous tracking and precise alignment. Docking therefore provides a practical test of their ability to extend beyond static manipulation.

\subsection{Dynamic Policies and Event-Based Cues in VLA}
VLAs are now extending toward dynamic environments. TrackVLA++~\cite{liu2025trackvla++} and CosFly-VLA~\cite{ren2026cosfly} use spatial reasoning, target memory, and visibility estimation to track moving objects under occlusion. ELAN4D~\cite{he2026elan4d} introduces 4D supervision to improve prediction of future robot states. However, high-precision docking under coupled unsteady motion remains less explored.

\looseness=-1

A corresponding challenge is to provide temporal information without repeatedly encoding static backgrounds. E-VLA uses event cameras to assist manipulation under poor illumination and motion blur~\cite{zhai2026vla}. However, this method relies on specialized neuromorphic sensors, limiting its applicability to standard robotic setups. Beyond hardware constraints, fusing external event features can destroy pretrained visual representations without bounded control. These challenges highlight the need for reasonable dynamic representations. 

\looseness=-1
\subsection{Auxiliary Representation Learning in VLA Models}
Auxiliary tasks are widely used in VLAs and reinforcement learning~\cite{lu202012,jaderberg2016reinforcement}. These objectives supervise intermediate representations during training, but their prediction heads are discarded at inference. Through shared parameters, they introduce useful inductive bias, improve representation learning, and reduce reliance on spurious correlations~\cite{jaderberg2016reinforcement,navon2020auxiliary}. Since internal layers evolve hierarchically from fine-grained spatial features to high-level semantics, supervision depth strongly dictates representation quality. Consequently, auxiliary-task effectiveness depends on both what is supervised and, crucially, where supervision enters the backbone.

\looseness=-1
Recent studies integrate auxiliary supervision for spatial representation, latent actions, planning, and end-effector trajectories~\cite{qu2025spatialvla,li2025qdepth,bu2025univla,chen2026oasis,huang2026thinkact,tu2026sg}. OASIS~\cite{chen2026oasis} aligns observations with actions through end-effector trajectory prediction. ThinkAct~\cite{huang2026thinkact} links reasoning and action through trajectory-constrained planning, whereas SG-VLA~\cite{tu2026sg} uses joint spatial supervision for rearrangement tasks.

Auxiliary spatial learning is gaining attention in embodied AI. However, supervising dynamic 3D target motions at intermediate layers under strong disturbances remains unexplored.

\pagebreak[4]
\section{\method{}}

\label{sec:method}
\looseness=-2

As shown in Fig.~\ref{fig:architecture}, \method{} contains two key components along the path from visual observation to action prediction. \semm{} extracts spatially aligned motion cues from history. \seal{} shapes selected hidden representations with kinematic information.
We evaluate \method{} on three VLA backbones. The following sections describe its implementation on OpenVLA-OFT.

\subsection{Motivation and Docking Task}

At time $t$, the policy receives a global image $I_t^g$, a wrist image $I_t^w$, the proprioceptive state $q_t$, and a language instruction $\ell$. It outputs a continuous action chunk of shape $H\times j$, where $H$ is the temporal horizon and each step contains $j$ joint-angle increments. Closed-loop execution enables continuous trajectory correction during docking. At inference, the policy uses only current and past observations, without access to ground-truth target poses or future observations.

Existing VLAs have two limitations in this task. On the one hand, a single image cannot reliably reveal target direction or motion phase.
Docking requires both target position and motion direction. A single frame cannot distinguish two target states with the same position but opposite velocities. \semm{} summarizes recent RGB changes in a compact motion map and fuses it with the current visual tokens. On the other hand, relying on end-to-end action loss fails to enforce explicit geometry inside the backbone. Without geometric constraints, intermediate representations easily lose track of fine-grained relative poses under rapid target motion, leading to frequent alignment and insertion failures. \seal{} can address this limitation by supervising target, end-effector, and relative docking states at specified layers.

\method{} encodes the global and wrist images with DINOv2~\cite{oquab2023dinov2} and SigLIP~\cite{tschannen2025siglip}. Visual tokens and language tokens are processed by the Transformer. A continuous action head regresses an action chunk from the final action-token states. \semm{} modifies only the global visual tokens, while \seal{} reads selected hidden visual tokens during training.

\subsection{The Principle of SEMM}
\looseness=-1

\semm{} compresses a short history of RGB images into a three-channel feature map that retains salient temporal changes.
\semm{} uses the global RGB stream rather than the wrist-camera stream to reduce motion cues caused by camera movement. The current frame is converted into a luminance map $Y_t$. The event threshold $\tau_t$ is dynamically set to the larger of a fixed lower bound and an adaptive percentile of intensity changes. Positive and negative variations are then separated:

\begin{equation}
\begin{aligned}
D_t &= Y_t-Y_{t-1}, \\
\tau_t &= \max\!\left(\tau_{\min},\,P_\kappa\!\left(\lvert D_t\rvert\right)\right), \\
E_t^+ &= \mathbb{I}\!\left[D_t>\tau_t\right],\qquad
E_t^- = \mathbb{I}\!\left[D_t<-\tau_t\right],
\end{aligned}
\label{eq:events}
\end{equation}
\looseness=-1
where $\tau_{\min}$ denotes a baseline cutoff that suppresses sensor noise. $P_\kappa$ represents the $\kappa$-th percentile of absolute intensity changes, allowing adaptation to global illumination shifts, and $\mathbb{I}[\cdot]$ is the indicator function. To retain recent changes from successive difference images, \semm{} maintains positive and negative event surfaces at three temporal scales:

\begin{equation}
S_t^{\pm,r}=\max\!\left(\rho_r S_{t-1}^{\pm,r},E_t^\pm\right), \quad r \in \{s, m, l\},
\label{eq:surfaces}
\end{equation}
\looseness=-1
where $S_t^{\pm, r} \in [0, 1]^{H \times W}$ denotes the decaying event surface for positive or negative changes at scale $r$. It is initialized with $S_0^{\pm, r} = \mathbf{0}$. The decay factor $\rho_r \in (0, 1)$ corresponds to short-, medium-, or long-horizon motion dynamics.

\begin{equation}
M_t=\begin{bmatrix}
0.5+0.5\left(S_t^{+,s}-S_t^{-,s}\right)\\[2pt]
0.5+0.5\left(S_t^{+,m}-S_t^{-,m}\right)\\[2pt]
\max\!\left(S_t^{+,l},S_t^{-,l}\right)
\end{bmatrix},
\label{eq:motion_map}
\end{equation}
\looseness=-1
where $M_t \in [0, 1]^{3 \times H \times W}$ denotes the assembled three-channel motion map, which is updated online. The first two channels encode motion polarity over short and medium time scales, while the third retains a longer motion history.

The assembled motion map $M_t$ must preserve fine spatial correspondence before entering the visual backbone. A lightweight three-layer CNN encodes $M_t$ into a spatial grid of motion patch tokens $Z_t^m \in \mathbb{R}^{N \times D_m}$, where $N = 16 \times 16 = 256$ matches the number of visual patches. Let $Z_t^g \in \mathbb{R}^{N \times D}$ denote the corresponding global visual tokens, with $D$ representing the hidden dimension of the Transformer. To integrate dynamic signals without disrupting pretrained visual features, the spatially gated residual fusion is defined as:

\begin{equation}
\begin{aligned}
G_t &= \sigma\!\left(W_g\operatorname{LN}\!\left([Z_t^g;Z_t^m]\right)+b_g\right),\\
\widetilde{Z}_t^g &= Z_t^g+G_t\odot W_m Z_t^m.
\end{aligned}
\label{eq:fusion}
\end{equation}

In this formulation, $[Z_t^g;Z_t^m]$ denotes channel-wise concatenation, $\operatorname{LN}$ is layer normalization, and $\sigma$ is the sigmoid activation. The linear layer $W_g \in \mathbb{R}^{D \times (D + D_m)}$ and learnable bias $b_g \in \mathbb{R}^D$ compute the spatial gating weights $G_t \in (0, 1)^{N \times D}$. The projection $W_m \in \mathbb{R}^{D \times D_m}$ maps motion tokens into the Transformer embedding space. The near-identity initialization keeps the fused visual tokens $\widetilde{Z}_t^g$ close to the pretrained visual tokens. Meanwhile, wrist-camera features remain unaffected, preserving standard token sequence lengths. To provide gradients to the CNN encoder during training, a lightweight MLP predicts target velocity and short-term displacement from pooled motion features.

\subsection{The Principle of SEAL}
\looseness=-2
\seal{} supervises 19 scalar state components across three auxiliary branches. The target branch predicts the target 3D position $p^o \in \mathbb{R}^3$ and its unit docking-axis vector $u^o \in \mathbb{R}^3$. These locate the socket center and define its opening orientation. The end-effector branch predicts the 3D tip position $p^e \in \mathbb{R}^3$ and unit insertion-axis vector $u^e \in \mathbb{R}^3$. To explicitly capture dynamic alignment, the relative branch directly predicts the 3D relative offset $p^r \in \mathbb{R}^3$. It also predicts the scalar dot product $c^r \in \mathbb{R}$ between the two axes, measuring their alignment. Finally, it predicts their vector cross product $s^r \in \mathbb{R}^3$, indicating rotational misalignment and the correction direction.

The auxiliary heads read visual observation tokens at selected hidden layers and predict target, end-effector, and relative docking states. Each head uses independent attention pooling followed by an MLP. Independent pooling allows each auxiliary head to attend to relevant visual regions:

\begin{equation}
\begin{aligned}
\alpha_{k,l,i}&=\operatorname{softmax}_i\!\left(w_k^{\mathsf T}\operatorname{LN}(h_{l,i})\right),\\
\hat{y}_t^k&=f_k\!\left(\sum_i\alpha_{k,l,i}h_{l,i}\right),
\end{aligned}
\label{eq:seal_attention}
\end{equation}
\looseness=-1
where $h_{l,i}$ is visual token $i$ at layer $l$, $w_k$ is the learned attention vector, $\alpha_{k,l,i}$ is the normalized token weight, $k$ identifies the task, and $f_k$ is its task-specific MLP.

The geometric consistency loss $L_{\mathrm{cons}}$ is defined as:

\begingroup
\small
\begin{equation}
L_{\mathrm{cons}}=\operatorname{SL}\!\left(\hat{p}^r,\hat{p}^o-\hat{p}^e\right)+\operatorname{SL}\!\left(\hat{c}^r,\hat{u}^e\!\cdot\!\hat{u}^o\right)+\operatorname{SL}\!\left(\hat{s}^r,\hat{u}^e\!\times\!\hat{u}^o\right),
\label{eq:consistency}
\end{equation}
\endgroup
\looseness=-1
where $L_{\mathrm{cons}}$ penalizes geometric discrepancies using the Smooth L1 Huber loss ($\operatorname{SL}$) to ensure robustness against spatial tracking noise. The first term constrains relative translation to match the coordinate difference. The remaining terms bind the predicted axis relations to the inner and cross products of the predicted axis vectors. This joint penalty anchors intermediate representations to physically consistent geometry.

\seal{} attaches its auxiliary heads to selected intermediate layers rather than the final layer. These dedicated heads are trained jointly with the primary action objective to directly shape internal representations.
This hierarchical supervision integrates naturally across different action head architectures. 

\subsection{Training and Inference}
\looseness=-1
During training, we jointly optimize the action loss, the \semm{} motion-readout loss, the \seal{} auxiliary losses, and the geometric consistency loss:

\begin{equation}
L=L_{\mathrm{act}}+\lambda_m L_{\mathrm{motion}} +\lambda_s\!\left[\sum_k\omega_k L_k+\lambda_c L_{\mathrm{cons}}\right].
\label{eq:objective}
\end{equation}
\looseness=-1

$L_{\mathrm{act}}$ is the action loss. $L_{\mathrm{motion}}$ is the Smooth L1 loss for target velocity and two-step displacement. $L_k$ is the Smooth L1 loss for auxiliary variable $k$, and $L_{\mathrm{cons}}$ is the consistency term in Eq.~\eqref{eq:consistency}. The coefficients $\lambda_m$, $\lambda_s$, and $\lambda_c$ weight the motion, \seal{}, and consistency terms. The coefficient $\omega_k$ balances the kinematic groups. All auxiliary labels are standardized with training-set statistics.

At inference, \method{} retains online \semm{} construction, motion encoding, gated fusion, and the action prediction pathway. Ground-truth auxiliary labels are used only during training and are not required at inference.

\section{Experimental Evaluation}

\label{sec:experiments}
Our real-to-sim-to-real evaluation uses recorded wind-disturbed trajectories for simulation, followed by physical testing. In simulation, we evaluate MARLIN-VLA across OpenVLA-OFT, SmolVLA, and $\pi_{0.5}$, ablate its components, and assess the effect of supervision depth on docking success. We then evaluate docking with gantry replay and direct wind disturbances.

At inference, the added parameters are 36.1M (0.52\%) for OpenVLA-OFT, 31.89M (0.95\%) for $\pi_{0.5}$, and 0.495M (0.11\%) for SmolVLA.

\subsection{Disturbance Trajectory Collection}

\begin{figure}[H]
    \centering
    \includegraphics[width=\columnwidth]{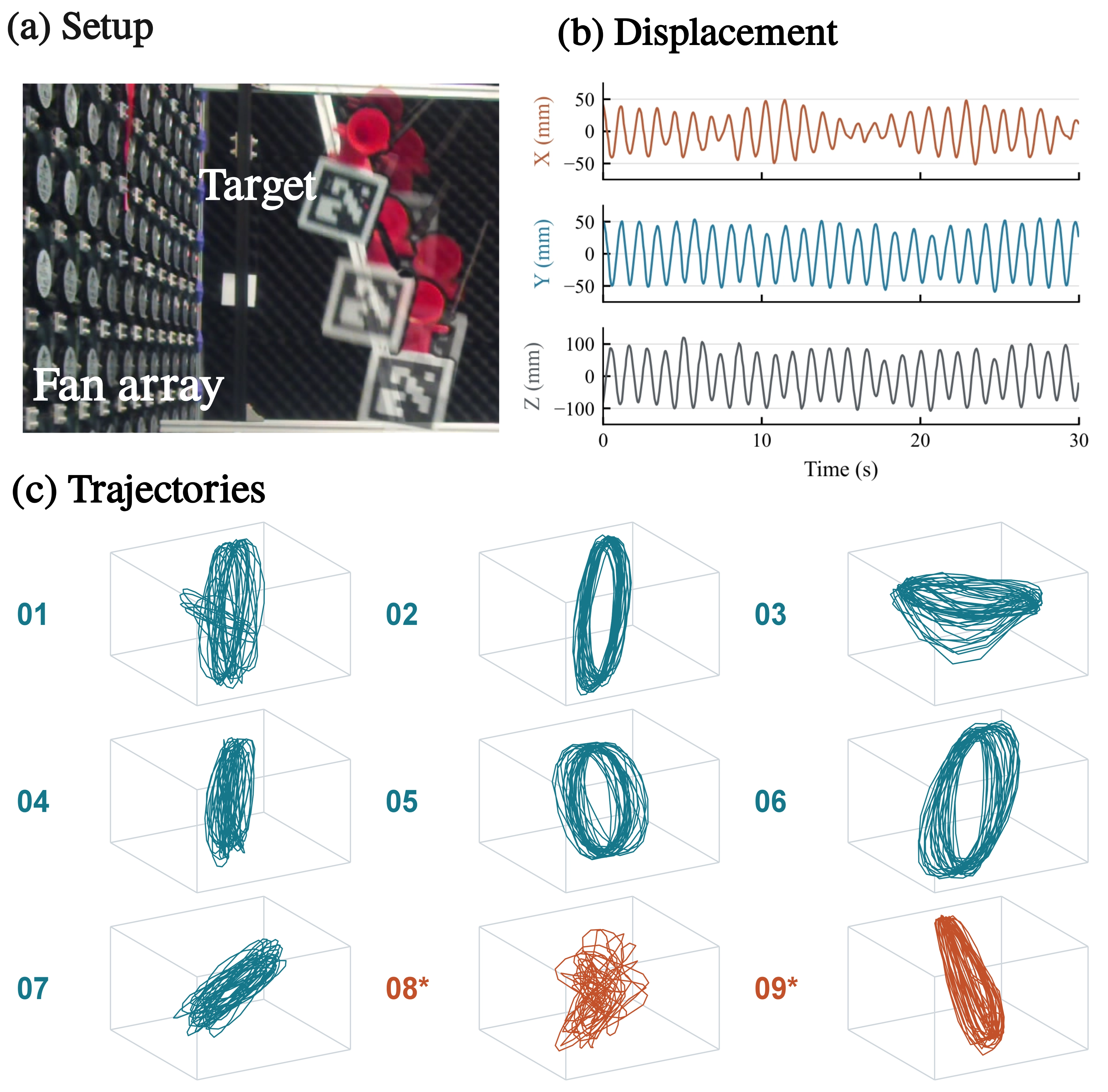}
    \caption{Recorded disturbance trajectories. (a) Wind-tunnel setup. (b) Target displacement showing quasi-periodic motion. (c) 9 recorded target trajectories. Asterisks denote held-out conditions.}
    \label{fig:disturbance_trajectories}
\end{figure}

We record nine random target trajectories inside a wind tunnel at a wind speed of 5~m/s. Fig.~\ref{fig:disturbance_trajectories} illustrates the recording setup and the resulting trajectories. A calibrated global camera tracks the target at 30~Hz for 30~s across conditions 01 through 09. Conditions 08 and 09 are reserved for testing after configurations are fixed. Neither policy training nor configuration selection uses these conditions, and their results do not inform subsequent adjustments. Along the $X$, $Y$, and $Z$ axes, the median amplitudes are 129.54~mm, 114.38~mm, and 227.92~mm, respectively.

The recorded trajectories exhibit quasi-periodic motion.

\begin{table}[!t]
    \caption{SEAL supervision depth and docking success. Each model is trained for 20,000 steps and evaluated over 450 episodes.}
    \label{tab:layer_search}
    \centering
    \small
    \setlength{\tabcolsep}{1pt}
    \renewcommand{\arraystretch}{1.46}

    \begin{tabular*}{\columnwidth}{@{\extracolsep{\fill}}ccccccc@{}}
        \toprule
        & & &
        \multicolumn{2}{c}{All conditions} &
        \multicolumn{2}{c}{Excluding 08/09} \\
        \cmidrule(lr){4-5}
        \cmidrule(l){6-7}
        \shortstack{E\\Layer} &
        \shortstack{T\\Layer} &
        \shortstack{R\\Layer} &
        \shortstack{Successes /\\Episodes} &
        \shortstack{Success\\Rate} &
        \shortstack{Successes /\\Episodes} &
        \shortstack{Success\\Rate} \\
        \midrule

        \textbf{2} & \textbf{23} & \textbf{20} &
        \textbf{211 / 450} & \textbf{46.89\%} &
        \textbf{172 / 350} & \textbf{49.14\%} \\

        29 & 14 & 23 &
        201 / 450 & 44.67\% & 170 / 350 & 48.57\% \\

        30 & 14 & 24 &
        180 / 450 & 40.00\% & 152 / 350 & 43.43\% \\

        12 & 12 & 12 &
        171 / 450 & 38.00\% & 140 / 350 & 40.00\% \\

        12 & 12 & 20 &
        167 / 450 & 37.11\% & 137 / 350 & 39.14\% \\

        27 & 19 & 2 &
        153 / 450 & 34.00\% & 126 / 350 & 36.00\% \\

        17 & 30 & 25 &
        147 / 450 & 32.67\% & 120 / 350 & 34.29\% \\

        7 & 11 & 9 &
        145 / 450 & 32.22\% & 121 / 350 & 34.57\% \\

        \textbf{32}$^{*}$ & \textbf{32} & \textbf{32} &
        \textbf{134 / 450} & \textbf{29.78\%} &
        \textbf{103 / 350} & \textbf{29.43\%} \\

        15 & 5 & 30 &
        133 / 450 & 29.56\% & 109 / 350 & 31.14\% \\

        12 & 4 & 12 &
        130 / 450 & 28.89\% & 102 / 350 & 29.14\% \\

        20 & 12 & 12 &
        130 / 450 & 28.89\% & 101 / 350 & 28.86\% \\

        20 & 20 & 20 &
        126 / 450 & 28.00\% & 103 / 350 & 29.43\% \\

        \midrule
        \multicolumn{4}{@{}l}{\textit{Reference (without SEAL)}} &
        \textit{27.6\%} & -- & -- \\
        \midrule

        23 & 1 & 15 &
        118 / 450 & 26.22\%$^{\dagger}$ &
        96 / 350 & 27.43\%$^{\dagger}$ \\

        2 & 23 & 21 &
        83 / 450 & 18.44\%$^{\dagger}$ &
        60 / 350 & 17.14\%$^{\dagger}$ \\

        4 & 12 & 12 &
        81 / 450 & 18.00\%$^{\dagger}$ &
        65 / 350 & 18.57\%$^{\dagger}$ \\

        10 & 28 & 5 &
        70 / 450 & 15.56\%$^{\dagger}$ &
        58 / 350 & 16.57\%$^{\dagger}$ \\

        12 & 20 & 12 &
        64 / 450 & 14.22\%$^{\dagger}$ &
        44 / 350 & 12.57\%$^{\dagger}$ \\

        12 & 12 & 4 &
        60 / 450 & 13.33\%$^{\dagger}$ &
        46 / 350 & 13.14\%$^{\dagger}$ \\

        \bottomrule
    \end{tabular*}

    \par\smallskip
    {\raggedright\footnotesize
    E: end-effector; T: target; R: relative state.\\
    $^{*}$ Final-layer supervision reference.\\
    $\dagger$ Below 27.6\%, the reference success rate across all conditions.
    \par}
\end{table}

\subsection{Simulation Environment and SEAL Configuration}

The dataset is collected via closed-loop DAgger~\cite{ross2011reduction} using a damped least-squares inverse kinematics method. The dataset contains 500 successful docking trajectories, with 400 used for training and 100 for validation. Each episode records global and wrist images, proprioceptive states, joint-delta actions, language instructions, and training-only labels for \seal{}. The target trajectory is replayed at its original spatial scale and speed. The simulation environment updates at 50~Hz, while the robot receives observations at 10~Hz and executes one action from each predicted chunk. Episodes are capped at 160 actions. The end-effector speed is limited to 30~mm/s. Success requires both crossing the valid socket entrance plane and achieving an insertion depth of at least 40~mm.

We compare 19 Transformer layer configurations. All include \semm{} and are trained for 20,000 steps on identical demonstrations. For OpenVLA-OFT, we select the configuration with the highest success rate on conditions 01--07, using 50 evaluation seeds per condition. The configuration is fixed before testing on conditions 08 and 09. Table~\ref{tab:layer_search} summarizes all 450 episodes per configuration; its all-condition ranking is descriptive, not the selection criterion. This comparison examines supervision-depth sensitivity, not a general layer-selection rule.

\looseness=-1
E2--T23--R20 is selected based on its highest success rate on conditions 01--07 (172/350, 49.14\%), where L32 achieves 29.43\%. Subsequent testing yields 39/100 (39.00\%) on conditions 08 and 09 combined, also the highest observed rate. Its overall success is 211/450 (46.89\%). Across all conditions, L32 achieves only 29.78\%, giving a gap of 17.11 percentage points and a 57.5\% relative gain for intermediate supervision. This configuration exceeds the 27.6\% baseline without \seal{} by 19.3 percentage points, demonstrating the substantial benefit of \seal{} with appropriate layer selection. However, six configurations fall below the baseline, underscoring the importance of where \seal{} is applied.
A well-chosen intermediate layer yields substantial gains, whereas an improper placement degrades policy performance. These contrasting outcomes demonstrate that auxiliary supervision is highly sensitive to layer depth.

\begin{figure*}[!t]
    \centering\includegraphics[width=\textwidth]{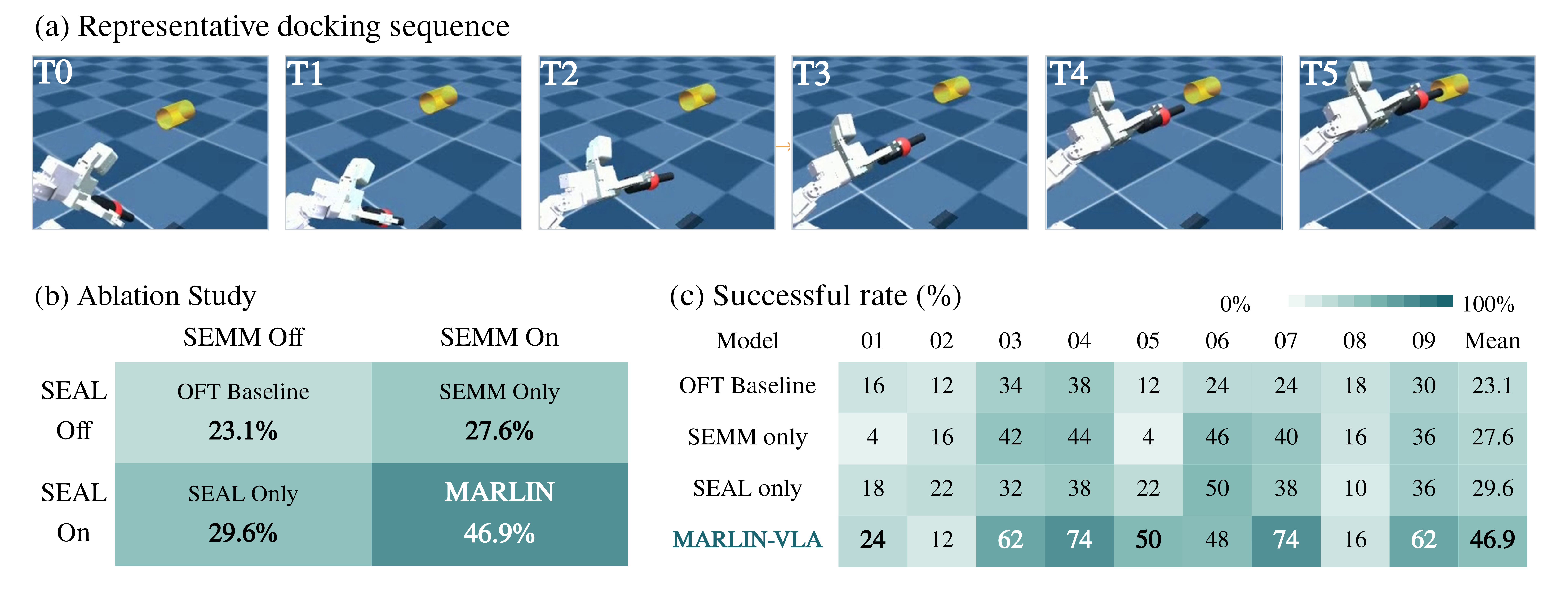}
    \caption{Docking performance in simulation. (a) The policy tracks and approaches a moving target for docking. (b) Combining SEMM and SEAL improves success over either component alone. (c) Performance varies across motion conditions. \method{} achieves the highest success rate in 66\% of the conditions.}
    \label{fig:simulation_ablation}
\end{figure*}

\begin{table}[!t]
\caption{Frozen-backbone position-probe errors (mm), averaged over three seeds. Lower errors are better. Mean reduction is relative to L32.}
\label{tab:posthoc_probe}
\centering
\small
\setlength{\tabcolsep}{1pt}
\renewcommand{\arraystretch}{1.85}
\begin{tabular*}{\columnwidth}{@{\extracolsep{\fill}}lccc@{}}
    \toprule
    Variable &
    \shortstack{Min-error\\layer / error} &
    \shortstack{Supervision\\layer / error} &
    \shortstack{Final\\layer / error} \\
    \midrule
    \shortstack[l]{End-effector\\position}
        & L10 / 3.00 & L2 / 4.28 & L32 / 4.68 \\
    Target position
        & L15 / 3.05 & L23 / 4.28 & L32 / 6.85 \\
    Relative position
        & L16 / 3.89 & L20 / 4.22 & L32 / 6.60 \\
    Mean reduction
        & 44.1\% & \textbf{27.3\%} & -- \\
    \bottomrule
\end{tabular*}
\end{table}

\begingroup
\setlength{\parskip}{4pt plus 2pt}
\makeatletter
\def\subsection{\@startsection{subsection}{2}{\z@}{1.5ex}%
{0.7ex}{\normalfont\normalsize\itshape}}
\makeatother
\subsection{Analysis of Supervision Placement in \seal{} }

We use post-hoc probes to examine the relationship between geometric decodability and docking performance.
The probes do not guide supervision-layer selection.

We freeze OpenVLA and train a separate geometric prediction head on visual features extracted from each selected Transformer layer. Each trained geometric prediction head is termed a \emph{probe}. Probe errors measure how accurately geometric states can be decoded from each layer. Complete layer-wise probing results are detailed in the appendix.

Table~\ref{tab:posthoc_probe} shows that different geometric variables reach their lowest decoding errors at distinct intermediate depths. The best docking configuration uses E2, T23, and R20, with a mean relative reduction in probe error of 27.3\% compared with L32.

Across all 19 configurations, position error shows a negative association with docking success. This trend suggests that feature decodability at a given layer partly aligns with its effectiveness for SEAL supervision. However, this association is not statistically significant, with Spearman's correlation $\rho = -0.429$. One comparison illustrates this distinction. With target and relative supervision fixed at L12, moving end-effector supervision from L12 to L20 lowers probe error but reduces docking success from 38.0\% to 28.9\%.

These probes characterize geometric decodability, not the representation changes caused by auxiliary supervision. Probe accuracy alone does not identify the best supervision placement. Auxiliary learning depends not only on which variables are supervised but also on where supervision is applied. Layer placement therefore deserves as much attention as auxiliary task design in VLAs.
\par\endgroup

\begin{table}[!t]
\caption{Trajectory accuracy and control smoothness in simulation. Lower is better. Column minima are bold.}
\label{tab:simulation_control}
\centering
\small
\setlength{\tabcolsep}{1pt}
\renewcommand{\arraystretch}{1.20}
\begin{tabular*}{\columnwidth}{@{\extracolsep{\fill}}lccccc@{}}
    \toprule
    Model &
    \shortstack{Mean\\actions} &
    \shortstack{Lateral error\\at max. depth\\(mm)} &
    \shortstack{Minimum\\error\\(mm)} &
    \shortstack{Accel.\\RMS\\($\mathrm{rad}/\mathrm{s}^2$)} &
    \shortstack{Reversal\\rate} \\
    \midrule
    OpenVLA-OFT &
    145.21 & 61.20 & 13.32 & 2.96 & \textbf{1.08} \\

    \semm{} only &
    143.28 & 53.60 & 12.63 & \textbf{2.84} & 1.15 \\

    \seal{} only &
    141.35 & 68.54 & 12.69 & 2.87 & 1.13 \\

    \method{} &
    \textbf{133.98} & \textbf{48.27} & \textbf{7.67} &
    2.98 & 1.19 \\
    \bottomrule
\end{tabular*}

\vspace{2pt}
\parbox{\columnwidth}{%
    \footnotesize
    \raggedright
    Mean actions: the average number of actions.
    Minimum error: minimum lateral error.
    Accel.\ RMS: root-mean-square joint acceleration.
Reversal rate: mean number of motion-direction reversals per joint per second.
}
\end{table}

\pagebreak[4]
\subsection{Component Ablation and Multi-Model Evaluation}
\looseness=-1
We evaluate whether \semm{} improves docking success over the single-frame baseline and whether it complements \seal{}. Auxiliary supervision uses E2--T23--R20. This paper also extends \method{} to SmolVLA and $\pi_{0.5}$ to evaluate cross-architecture improvements against baselines. All configurations share the same training data and evaluation seeds over 450 episodes each. The test environment and success criteria match those used in the preceding simulation experiments, with the docking process shown in Fig.~\ref{fig:simulation_ablation}(a).

\looseness=-1

\looseness=-1
Overall success rises from 23.1\% to 46.9\%, a 103.0\% relative gain (Fig.~\ref{fig:simulation_ablation}(b)); respective 95\% Wilson intervals are 19.5--27.2\% and 42.3--51.5\%. On conditions 08 and 09, success rises from 24.0\% to 39.0\% (Fig.~\ref{fig:simulation_ablation}(c)).

The ablation results indicate complementary benefits from \seal{} and \semm{}. Using \seal{} alone increases strict docking success by 6.5 percentage points to 29.6\%, while \semm{} alone achieves 27.6\%. Combining both components raises the success rate to 46.9\%, exceeding the respective single-component variants by 17.3 and 19.3 percentage points.

As shown in Table~\ref{tab:simulation_control}, \method{} reduces the minimum lateral error from 13.32~mm to 7.67~mm and lowers the mean action count to 133.98. However, joint-acceleration RMS and direction-reversal rates rise slightly. These changes suggest a trade-off between docking performance and motion smoothness.

We further evaluate \method{} with $\pi_{0.5}$ and SmolVLA (Table~\ref{tab:backbone_generalization}). For each backbone, we randomly choose a single supervision-layer configuration before evaluation, without searching over alternatives. The end-effector, target, and relative-state supervision layers are L8, L8, and L12 for $\pi_{0.5}$, and L6, L10, and L10 for SmolVLA.

\begin{table}[!t]
    \caption{Simulation docking success across three VLA models. MARLIN-VLA improves both overall and held-out success across all three models.}
    \label{tab:backbone_generalization}
    \centering
    \small
    \setlength{\tabcolsep}{1pt}
    \renewcommand{\arraystretch}{1.20}
    \begin{tabular*}{\columnwidth}{@{\extracolsep{\fill}}lcccc@{}}
        \toprule
        & \multicolumn{2}{c}{Overall success}
        & \multicolumn{2}{c}{Held-out success} \\
        \cmidrule(lr){2-3}\cmidrule(l){4-5}
        Model & Baseline & \method{} & Baseline & \method{} \\
        \midrule
        OpenVLA-OFT & 23.1\% & \textbf{46.9\%} & 24.0\% & \textbf{39.0\%} \\
        SmolVLA & 11.1\% & \textbf{27.3\%} & 9.0\% & \textbf{31.0\%} \\
        $\pi_{0.5}$ & 34.9\% & \textbf{44.7\%} & 28.0\% & \textbf{45.0\%} \\
        \bottomrule
    \end{tabular*}
\end{table}
\looseness=-1

Evaluating held-out conditions 08 and 09 confirms that \method{} provides substantial gains on previously unseen disturbance trajectories. On these test trajectories, \method{} improves strict success from 9.0\% to 31.0\% for SmolVLA, and from 28.00\% to 45.00\% for $\pi_{0.5}$, representing relative gains of 244.4\% and 60.7\%, respectively.

\begin{figure*}[!t]
    \centering
    \includegraphics[width=\textwidth]{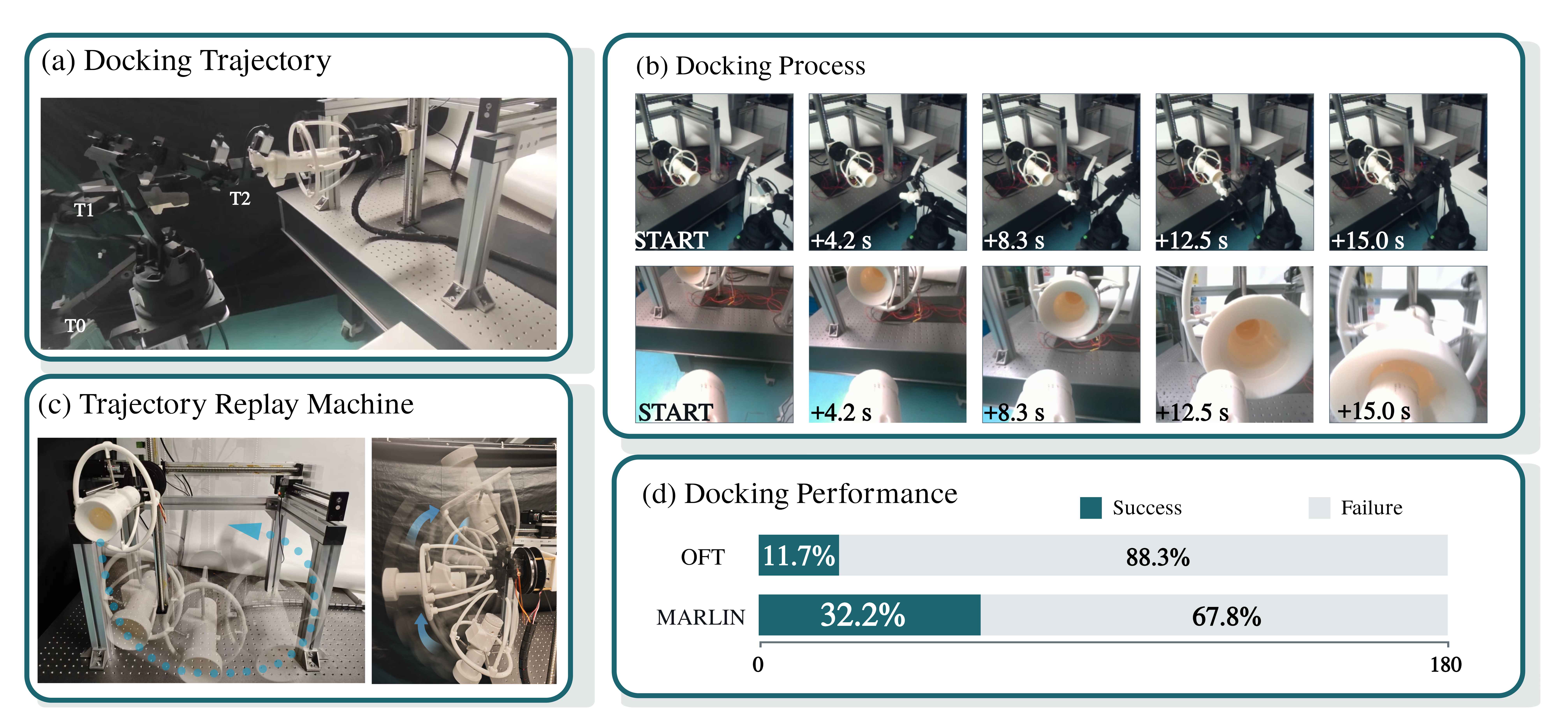}
    \caption{Real-robot gantry-replay evaluation.
(a) Representative robot trajectory during docking.
(b) Global and wrist camera sequences showing closed-loop insertion.
(c) Translational and rotational replay of recorded target motion.
(d) MARLIN-VLA improves strict success from 11.7\% to 32.2\%, with 180 trials per policy.}
\label{fig:real_setup}

\end{figure*}

\begin{figure}[!t]
    \centering
    \includegraphics[width=0.92\columnwidth]{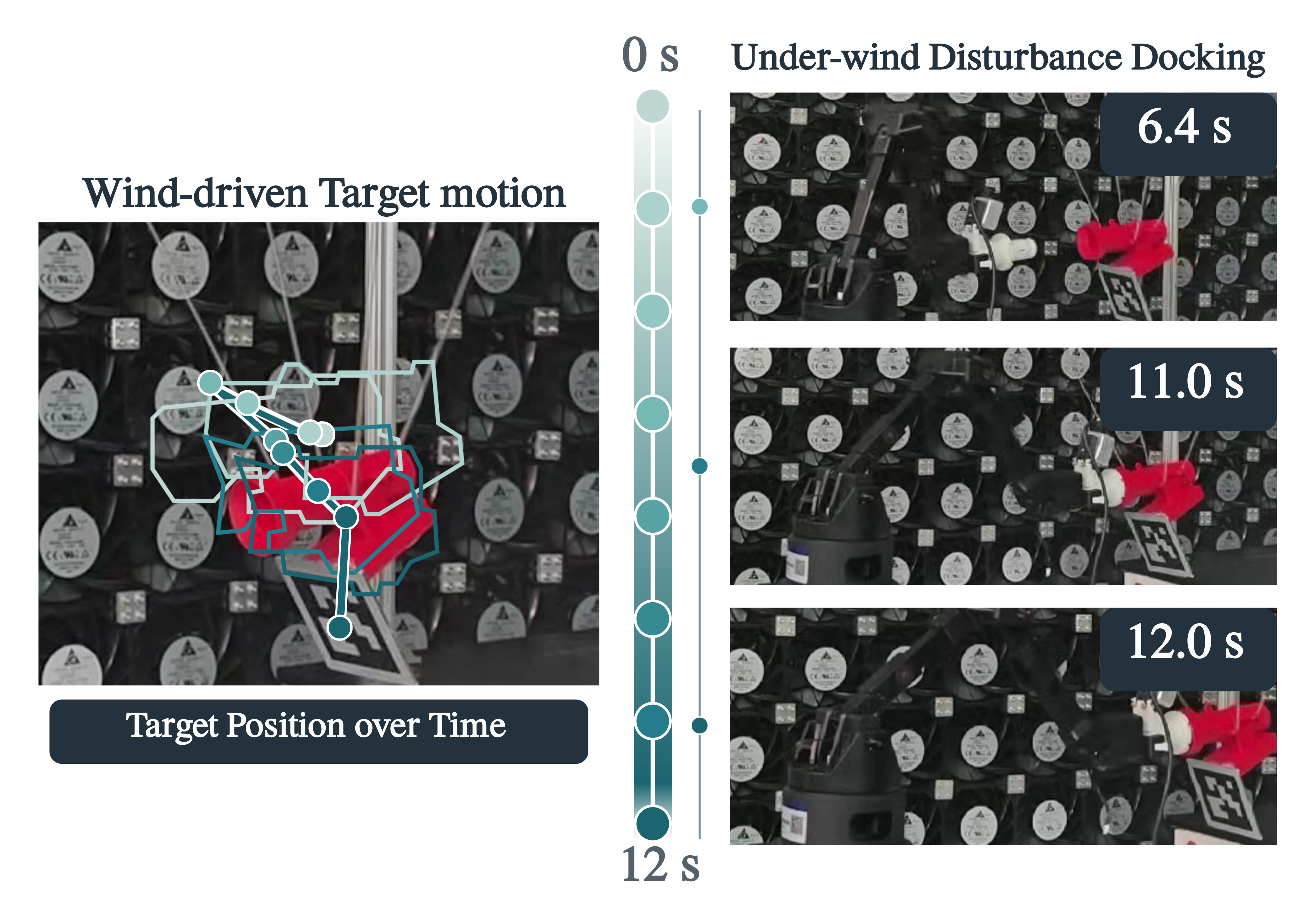}
    \caption{Direct docking under 5 m/s wind. Target-position history and image sequences show closed-loop tracking, alignment, and docking.}
    \label{fig:direct_wind_docking}
\end{figure}

\subsection{Real-World Test with Gantry and Wind Disturbances}
\looseness=-1
Fig.~\ref{fig:real_setup}(c) illustrates the physical docking platform comprising a three-axis gantry and an integrated rotation mechanism. The system replays recorded target positions and orientations. This prescribed motion continues after contact. Initial target positions vary within a $10 \times 10 \times 10$~cm volume, with randomized starting phases. We collect 270 physical demonstrations using a leader-follower teleoperation arm. Both policies are independently fine-tuned from the base model using these demonstrations and the same training budget. Gantry records provide the target-position and axis-direction labels for \seal{}.

Fig.~\ref{fig:real_setup}(a) and (b) show representative camera observations during docking. VLA inference and ROS 1 run on an RTX 5090 system, while a Raspberry Pi replays the trajectories. These results characterize docking under full-speed disturbances.

Docking succeeds when the mating end faces contact, which is possible only after full insertion. The distance from the docking tip to its mating end face is $50\,\mathrm{mm}$. The setup comprises an Alicia-D arm, a global camera (Pixelxyz, d455m), and a wrist camera (Intel RealSense Depth Camera, D405). In the real-world experiments, the target socket has an inner diameter of $39\,\mathrm{mm}$, and the insertion rod has an outer diameter of $35\,\mathrm{mm}$.

Across 180 paired trials totaling 360 runs, success rises from 11.7\% to 32.2\%, as illustrated in Fig.~\ref{fig:real_setup}(d). Respective 95\% Wilson confidence intervals are 7.8--17.2\% and 25.8--39.4\%. The two-sided exact McNemar test yields \mbox{$p=7.51\times10^{-7}$}.

\looseness=-1
Finally, we evaluated \method{} inside a wind tunnel at a wind speed of $5~\mathrm{m/s}$. The policy successfully docked with the target undergoing wind-induced vibrations. \method{} succeeded in 6 of 30 trials in this complex environment. In contrast, the OpenVLA-OFT baseline succeeded in only 1 of 30 trials. Fig.~\ref{fig:direct_wind_docking} illustrates the docking process, continuous orientation adjustment, and successful contact within 12~s. These results demonstrate feasibility under real wind disturbances, not robustness across disturbance conditions.

\section{Conclusions and Future Work}

\label{sec:conclusion}

This paper presents \method{} for docking under wind disturbances, combining motion information from \semm{} with intermediate geometric supervision from \seal{}. Simulations demonstrate improved docking success, while gantry and wind-tunnel experiments provide initial evidence of feasibility. Component ablations show that SEMM and SEAL complement each other and jointly achieve the highest success among tested variants. Layer-configuration comparisons demonstrate that supervision placement strongly affects control performance. Suitable intermediate layers outperform final-layer supervision, whereas unsuitable choices reduce success below the baseline. Probing experiments examine how hidden-layer decodability relates to auxiliary layer selection. These findings guide the use of motion information and geometric supervision in embodied manipulation.

\vspace{4pt}
Future work will expand hardware evaluations with more trials and backbones across a broader range of wind speeds, directions, and turbulence. It will also improve motion smoothness while preserving docking responsiveness. Additionally, we will investigate optimization algorithms to automate and improve intermediate layer selection.

\pagebreak[4]
\raggedbottom
\let\layoutbibitem\bibitem
\renewcommand{\bibitem}[1]{\layoutbibitem{#1}\looseness=-1}
\bibliographystyle{IEEEtran}
\bibliography{references}

@article{bu2025univla,
  title={Univla: Learning to act anywhere with task-centric latent actions},
  author={Bu, Qingwen and Yang, Yanting and Cai, Jisong and Gao, Shenyuan and Ren, Guanghui and Yao, Maoqing and Luo, Ping and Li, Hongyang},
  journal={arXiv preprint arXiv:2505.06111},
  year={2025}
}

@article{chen2026oasis,
  title={OASIS: Observation-Action Space Alignment via SE (3) Trajectory Prediction for Robotic Manipulation},
  author={Chen, Xinzhe and Ren, Sihua and Huang, Liqi and Sun, Haowen and Li, Mingyang and Chen, Xingyu and Liu, Zeyang and Lan, Xuguang},
  journal={arXiv preprint arXiv:2605.25829},
  year={2026}
}

@article{he2026elan4d,
  title={ELAN4D: Embodiment-Centric 4D Supervision for Vision-Language-Action Models via Plug-and-Play Adaptation},
  author={He, Zeyuan and Yang, Bowen and Fang, Zhirui and Zhou, Keru and Jiang, Lei and Qian, Jingjing and Mo, Fan and Yan, Junchi and Torr, Philip and Li, Xiu and others},
  journal={arXiv preprint arXiv:2605.30484},
  year={2026}
}

@article{huang2026thinkact,
  title={Thinkact: Vision-language-action reasoning via reinforced visual latent planning},
  author={Huang, Chi-Pin and Wu, Yueh-Hua and Chen, Min-Hung and Wang, Frank and Yang, Fu-En},
  journal={Advances in Neural Information Processing Systems},
  volume={38},
  pages={82782--82802},
  year={2026}
}

@inproceedings{inoue2017deep,
  title={Deep reinforcement learning for high precision assembly tasks},
  author={Inoue, Tadanobu and De Magistris, Giovanni and Munawar, Asim and Yokoya, Tsuyoshi and Tachibana, Ryuki},
  booktitle={2017 IEEE/RSJ International Conference on Intelligent Robots and Systems (IROS)},
  pages={819--825},
  year={2017},
  organization={IEEE}
}

@article{jaderberg2016reinforcement,
  title={Reinforcement learning with unsupervised auxiliary tasks},
  author={Jaderberg, Max and Mnih, Volodymyr and Czarnecki, Wojciech Marian and Schaul, Tom and Leibo, Joel Z and Silver, David and Kavukcuoglu, Koray},
  journal={arXiv preprint arXiv:1611.05397},
  year={2016}
}

@inproceedings{jain2020flying,
  title={Flying batteries: In-flight battery switching to increase multirotor flight time},
  author={Jain, Karan P and Mueller, Mark W},
  booktitle={2020 IEEE International Conference on Robotics and Automation (ICRA)},
  pages={3510--3516},
  year={2020},
  organization={IEEE}
}

@inproceedings{jayarathne2025autonomous,
  title={Autonomous helicopter aerial refueling: controller design and performance guarantees},
  author={Jayarathne, Damsara and Paternain, Santiago and Mishra, Sandipan},
  booktitle={2025 American Control Conference (ACC)},
  pages={959--964},
  year={2025},
  organization={IEEE}
}

@article{kim2024openvla,
  title={Openvla: An open-source vision-language-action model},
  author={Kim, Moo Jin and Pertsch, Karl and Karamcheti, Siddharth and Xiao, Ted and Balakrishna, Ashwin and Nair, Suraj and Rafailov, Rafael and Foster, Ethan and Lam, Grace and Sanketi, Pannag and others},
  journal={arXiv preprint arXiv:2406.09246},
  year={2024}
}

@article{kim2025fine,
  title={Fine-tuning vision-language-action models: Optimizing speed and success},
  author={Kim, Moo Jin and Finn, Chelsea and Liang, Percy},
  journal={arXiv preprint arXiv:2502.19645},
  year={2025}
}

@article{li2025qdepth,
  title={QDepth-VLA: Quantized depth prediction as auxiliary supervision for vision-language-action models},
  author={Li, Yixuan and Chen, Yuhui and Zhou, Mingcai and Li, Haoran and Zhang, Zhengtao and Zhao, Dongbin},
  journal={arXiv preprint arXiv:2510.14836},
  year={2025}
}

@article{liu2025trackvla++,
  title={Trackvla++: Unleashing reasoning and memory capabilities in vla models for embodied visual tracking},
  author={Liu, Jiahang and Qi, Yunpeng and Zhang, Jiazhao and Li, Minghan and Wang, Shaoan and Wu, Kui and Ye, Hanjing and Zhang, Hong and Chen, Zhibo and Zhong, Fangwei and others},
  journal={arXiv preprint arXiv:2510.07134},
  year={2025}
}

@inproceedings{lu202012,
  title={12-in-1: Multi-task vision and language representation learning},
  author={Lu, Jiasen and Goswami, Vedanuj and Rohrbach, Marcus and Parikh, Devi and Lee, Stefan},
  booktitle={2020 IEEE/CVF conference on computer vision and pattern recognition (CVPR)},
  pages={10434--10443},
  year={2020},
  organization={IEEE}
}

@article{martinez2013vision,
  title={A vision-based strategy for autonomous aerial refueling tasks},
  author={Mart{\'\i}nez, Carol and Richardson, Thomas and Thomas, Peter and Du Bois, Jonathan Luke and Campoy, Pascual},
  journal={Robotics and Autonomous Systems},
  volume={61},
  number={8},
  pages={876--895},
  year={2013},
  publisher={Elsevier}
}

@article{navon2020auxiliary,
  title={Auxiliary learning by implicit differentiation},
  author={Navon, Aviv and Achituve, Idan and Maron, Haggai and Chechik, Gal and Fetaya, Ethan},
  journal={arXiv preprint arXiv:2007.02693},
  year={2020}
}

@article{paravisi2019unmanned,
  title={Unmanned surface vehicle simulator with realistic environmental disturbances},
  author={Paravisi, Marcelo and H. Santos, Davi and Jorge, Vitor and Heck, Guilherme and Gon{\c{c}}alves, Luiz Marcos and Amory, Alexandre},
  journal={Sensors},
  volume={19},
  number={5},
  pages={1068},
  year={2019},
  publisher={MDPI}
}

@inproceedings{paris2020dynamic,
  title={Dynamic landing of an autonomous quadrotor on a moving platform in turbulent wind conditions},
  author={Paris, Aleix and Lopez, Brett T and How, Jonathan P},
  booktitle={2020 IEEE International Conference on Robotics and Automation (ICRA)},
  pages={9577--9583},
  year={2020},
  organization={IEEE}
}

@article{qu2025spatialvla,
  title={Spatialvla: Exploring spatial representations for visual-language-action model},
  author={Qu, Delin and Song, Haoming and Chen, Qizhi and Yao, Yuanqi and Ye, Xinyi and Ding, Yan and Wang, Zhigang and Gu, JiaYuan and Zhao, Bin and Wang, Dong and others},
  journal={arXiv preprint arXiv:2501.15830},
  year={2025}
}

@article{ren2026cosfly,
  title={CosFly-VLA: A Spatially Aware Vision-Language-Action Model for UAV Tracking},
  author={Ren, Ruilong and Cheng, Songsheng and Zhou, Yunpeng and Chen, Hanxuan and Wang, Xiangyue and Zeng, Tianle and Yuan, Shuai and Li, Binbo and Guo, Hanzhong and Pei, Ji and others},
  journal={arXiv preprint arXiv:2607.15004},
  year={2026}
}

@inproceedings{ross2011reduction,
  title={A reduction of imitation learning and structured prediction to no-regret online learning},
  author={Ross, St{\'e}phane and Gordon, Geoffrey and Bagnell, Drew},
  booktitle={Proceedings of the fourteenth international conference on artificial intelligence and statistics},
  pages={627--635},
  year={2011},
  organization={JMLR Workshop and Conference Proceedings}
}

@inproceedings{saviolo2023autocharge,
  title={Autocharge: Autonomous charging for perpetual quadrotor missions},
  author={Saviolo, Alessandro and Mao, Jeffrey and Radhakrishnan, Vivek and Loianno, Giuseppe and others},
  booktitle={IEEE International Conference on Robotics and Automation (ICRA)},
  year={2023}
}

@article{tu2026sg,
  title={SG-VLA: Learning Spatially-Grounded Vision-Language-Action Models for Mobile Manipulation},
  author={Tu, Ruisen and Shukla, Arth and Yoo, Sohyun and Li, Xuanlin and Li, Junxi and Xie, Jianwen and Su, Hao and Tu, Zhuowen},
  journal={arXiv preprint arXiv:2603.22760},
  year={2026}
}

@article{zhai2026vla,
  title={E-VLA: Event-Augmented Vision-Language-Action Model for Dark and Blurred Scenes},
  author={Zhai, Jiajun and Shi, Hao and Guo, Shangwei and Yang, Kailun and Wang, Kaiwei},
  journal={arXiv preprint arXiv:2604.04834},
  year={2026}
}

@article{brohan2023rt,
  title={Rt-2: Vision-language-action models transfer web knowledge to robotic control},
  author={Brohan, Anthony and Brown, Noah and Carbajal, Justice and Chebotar, Yevgen and Chen, Xi and Choromanski, Krzysztof and Ding, Tianli and Driess, Danny and Dubey, Avinava and Finn, Chelsea and others},
  journal={arXiv preprint arXiv:2307.15818},
  year={2023}
}

@article{liu2019novel,
  title={Novel docking controller for autonomous aerial refueling with probe direct control and learning-based preview method},
  author={Liu, Yiheng and Wang, Honglun and Fan, Jiaxuan},
  journal={Aerospace science and technology},
  volume={94},
  pages={105403},
  year={2019},
  publisher={Elsevier}
}

@article{zhang2023auv,
  title={AUV 3D docking control using deep reinforcement learning},
  author={Zhang, Tianze and Miao, Xuhong and Li, Yibin and Jia, Lei and Wei, Zheng and Gong, Qingtao and Wen, Tao},
  journal={Ocean engineering},
  volume={283},
  pages={115021},
  year={2023},
  publisher={Elsevier}
}

@article{oquab2023dinov2,
  title={Dinov2: Learning robust visual features without supervision},
  author={Oquab, Maxime and Darcet, Timoth{\'e}e and Moutakanni, Th{\'e}o and Vo, Huy and Szafraniec, Marc and Khalidov, Vasil and Fernandez, Pierre and Haziza, Daniel and Massa, Francisco and El-Nouby, Alaaeldin and others},
  journal={arXiv preprint arXiv:2304.07193},
  year={2023}
}

@article{tschannen2025siglip,
  title={Siglip 2: Multilingual vision-language encoders with improved semantic understanding, localization, and dense features},
  author={Tschannen, Michael and Gritsenko, Alexey and Wang, Xiao and Naeem, Muhammad Ferjad and Alabdulmohsin, Ibrahim and Parthasarathy, Nikhil and Evans, Talfan and Beyer, Lucas and Xia, Ye and Mustafa, Basil and others},
  journal={arXiv preprint arXiv:2502.14786},
  year={2025}
}





\begingroup
\section*{Appendix}
\noindent
\begin{minipage}[t]{\columnwidth}
    \vspace{0pt}
    \makeatletter\def\@captype{table}\makeatother
    \centering
    \caption{Training and model hyperparameters.}
    \label{tab:hyperparameters}
    \footnotesize
    \setlength{\tabcolsep}{0.5pt}
    \renewcommand{\arraystretch}{1.0}
    \begin{tabular*}{\linewidth}{@{\extracolsep{\fill}}lcc@{}}
        \toprule
        Symbol &Description &Value \\
        \midrule
        $H$    & Action prediction horizon & 10 \\
        $j$     & Action dimension       & 6 \\
        $\tau_{\min}$  & Threshold  & 0.035 \\
        $\kappa$       &Percentile      & 88 \\

        $\rho_s$, $\rho_m$, $\rho_l$  & Decay Factors         & 0.45, 0.76, 0.93 \\
         $N$       & Patches  & 256 \\
        $D_{m}$      & Hidden width & 256 \\
        \midrule
        $\lambda_{m}$   & -- &0.02\\
        $\lambda_{s}$      & -- &0.02\\
        $\lambda_{c}$           & --&0.1 \\
        $\omega_{k}$           & -- &1\\
        \bottomrule
    \end{tabular*}
\end{minipage}
\par\medskip\noindent
\begin{minipage}[t]{\columnwidth}
\vspace{0pt}
\refstepcounter{table}
\label{tab:all_layer_probe_results}

\centering
\footnotesize
\textbf{TABLE \thetable}\\[-0.5mm]
\textit{Layer-wise frozen-backbone probe errors. Position: RMSE in mm.
Axis: angular MAE in degrees. Bold: minimum error.}\\[1.5mm]

\renewcommand{\arraystretch}{1.125}
\setlength{\tabcolsep}{0.25pt}

\begin{minipage}[t]{0.49\linewidth}
\vspace{0pt}
\begin{tabular*}{\linewidth}{@{\extracolsep{\fill}}lcccc@{}}
\hline
\multicolumn{5}{c}{\textbf{Layers 1--16}} \\
\hline
\scriptsize Layer & \scriptsize EE & \scriptsize Target & \scriptsize Relative & \scriptsize Axis \\
      & \scriptsize RMSE & \scriptsize RMSE & \scriptsize RMSE & \scriptsize MAE \\
\hline
L1  & 4.025 & 3.483 & 7.505 & 1.489 \\
L2  & 4.283 & 3.261 & 7.505 & 1.446 \\
L3  & 3.817 & 3.953 & 6.413 & 1.601 \\
L4  & 4.564 & 4.713 & 7.393 & 1.447 \\
L5  & 3.640 & 3.646 & 6.328 & 1.746 \\
L6  & 3.950 & 4.375 & 6.950 & 1.642 \\
L7  & 3.489 & 3.808 & 7.012 & 1.541 \\
L8  & 3.829 & 3.696 & 6.638 & 1.713 \\
L9  & 3.871 & 3.219 & 5.872 & 1.728 \\
L10 & \textbf{3.008} & 3.346 & 5.617 & 1.669 \\
L11 & 3.276 & 3.709 & 4.948 & 1.622 \\
L12 & 3.244 & 3.811 & 5.379 & 1.559 \\
L13 & 3.360 & 3.766 & 4.526 & 1.520 \\
L14 & 3.585 & 3.220 & 4.223 & 1.604 \\
L15 & 3.630 & \textbf{3.046} & 4.477 & 1.413 \\
L16 & 3.297 & 3.142 & \textbf{3.891} & 1.613 \\
\hline
\end{tabular*}
\end{minipage}\hfill
\begin{minipage}[t]{0.49\linewidth}
\vspace{0pt}
\begin{tabular*}{\linewidth}{@{\extracolsep{\fill}}lcccc@{}}
\hline
\multicolumn{5}{c}{\textbf{Layers 17--32}} \\
\hline
\scriptsize Layer & \scriptsize EE & \scriptsize Target & \scriptsize Relative & \scriptsize Axis \\
      & \scriptsize RMSE & \scriptsize RMSE & \scriptsize RMSE & \scriptsize MAE \\
\hline
L17 & 3.244 & 3.174 & 4.663 & 1.396 \\
L18 & 3.242 & 3.429 & 4.223 & \textbf{1.360} \\
L19 & 3.133 & 3.358 & 4.123 & 1.455 \\
L20 & 3.052 & 3.629 & 4.219 & 1.482 \\
L21 & 3.172 & 3.578 & 4.454 & 1.577 \\
L22 & 3.211 & 3.187 & 4.403 & 1.468 \\
L23 & 3.135 & 4.286 & 4.772 & 1.433 \\
L24 & 3.282 & 3.542 & 4.523 & 1.498 \\
L25 & 3.328 & 3.745 & 4.391 & 1.639 \\
L26 & 3.239 & 3.842 & 4.907 & 1.562 \\
L27 & 3.517 & 4.316 & 5.160 & 1.396 \\
L28 & 3.531 & 4.023 & 5.145 & 1.535 \\
L29 & 3.547 & 4.038 & 4.941 & 1.606 \\
L30 & 3.412 & 4.127 & 5.279 & 1.553 \\
L31 & 3.598 & 4.366 & 5.495 & 1.752 \\
L32 & 4.676 & 6.845 & 6.599 & 2.065 \\
\hline
\end{tabular*}
\end{minipage}
\end{minipage}
\endgroup

\end{document}